\documentclass{article}
\usepackage{graphicx}
\usepackage[a4paper,margin=2.5cm]{geometry}
\usepackage{authblk}
\usepackage{makecell}
\usepackage{multirow}
\usepackage{booktabs}
\usepackage[utf8]{inputenc}
\usepackage[T1]{fontenc}
\usepackage{bm}
\usepackage{amsmath}
\usepackage{xcolor}
\usepackage{rotating}
\usepackage{booktabs}
\usepackage{tabularx}
\usepackage{array}
\usepackage{amsmath}
\usepackage{placeins}
\providecommand{\JournalTitle}[1]{#1}

\DeclareMathOperator*{\argmax}{argmax}

\RequirePackage[superscript,biblabel,nomove]{cite}
\usepackage{hyperref}
\hypersetup{
    colorlinks=true,
    citecolor=blue,
    linkcolor=black,
    urlcolor=blue
}

\title{Implementation Variability Makes Sepsis-3 an Inconsistent Measuring Model for Early AI Prediction on Clinical Data}
\author[1]{Jan Mackensen\thanks{Corresponding author: mackensen@cl.uni-heidelberg.de}}
\author[1]{Michael Staniek}
\author[1]{Yutong He}
\author[2]{Verena Schneider‑Lindner}
\author[1,3]{Stefan Riezler}

\affil[1]{Department of Computational Linguistics, Heidelberg University, Im Neuenheimer Feld 325, 69120 Heidelberg, Germany}
\affil[2]{Department of Anesthesiology, Surgical Intensive Care Medicine and Pain Medicine, Medical Faculty Mannheim, Heidelberg University, Theodor‑Kutzer‑Ufer 1‑3, 68167 Mannheim, Germany}
\affil[3]{Interdisciplinary Center for Scientific Computing (IWR), Heidelberg University, Im Neuenheimer Feld 205, 69120 Heidelberg, Germany}

\date{}

\begin{document}

\maketitle

\begin{abstract}
Electronic health records (EHRs) have enabled AI-assisted early disease prediction. Most approaches apply consensus definitions to future clinical values and train models to predict the resulting labels from earlier observations. Using Sepsis-3 as example, we show that measurement variability limits consensus-based approaches. We distinguish variability in fundamental clinical measurements from implementation variability in derived measurement functions, including suspected infection (SI), organ dysfunction (OD), and sepsis onset. A variance component analysis of an inter-definition comparison identifies SI as primary contributor, followed by sepsis onset and OD. Similar patterns emerge when comparing Sepsis-3 implementations with site-specific expert labels. This disagreement propagates to machine learning: models trained on Sepsis-3 labels significantly underperform expert-trained models by up to 18 AUROC and 13 F1 points against ground-truth labels.
Measurement variability has two consequences: Published AI results are difficult to compare because seemingly identical Sepsis-3 labels differ across studies. Discrepancies between Sepsis-3 and expert labels reduce predictive performance on site-specific ground-truth. We show that aligning implementations with expert labels reduces the gap to 3 AUROC points and 2 F1 points, however, there is no unique best definition for diagnostic and prognostic tasks. Thus, transparent reporting of implementations is essential for reproducibility and comparability in AI research.
\end{abstract}

\section*{Introduction}
Machine learning on electronic health records promises to support early disease prediction by training AI models on large collections of historical vital signs, physiological measurements, and laboratory results. A key prerequisite for such models is the availability of reliable disease labels and accurate onset times. However, these annotations are rarely documented routinely by clinicians. The standard solution is to generate labels retrospectively by applying medical consensus definitions for disease diagnosis to EHR data. Using early sepsis prediction as an example, we show that measurement variability limits this approach to consensus-based training and evaluation of AI models. 

Sepsis is among the leading causes of mortality in intensive care units (ICUs) worldwide~\cite{LaViaETAL:25,GrayETAL:25}. Early detection is therefore essential to enable timely clinical intervention before patients deteriorate to life-threatening stages~\cite{FerrerETAL:14}. The consensus-based solution to create automatic labels is to apply the Sepsis-3 consensus definition~\cite{SingerETAL:16,SeymourETAL:16} to future clinical values in EHR data, and to train AI prediction models to infer the Sepsis-3 label from clinical variables measured several hours before the prediction time point. Numerous studies follow this paradigm while referring to their labeling procedure simply as an implementation of the Sepsis-3 definition (see, e.g., recent reviews~\cite{MoorETAL:21,IslamETAL:23,BomrahETAL:24,ShanmugamETAL:25,LiETAL:25_sepsis}). Yet, despite relying on the same consensus definition and the same underlying clinical measurements, these implementations often produce substantially different labels. Understanding this variability and its implications for early AI prediction is the goal of this work.

\begin{figure}[!htb]
    \centering
    \includegraphics[width=\textwidth]{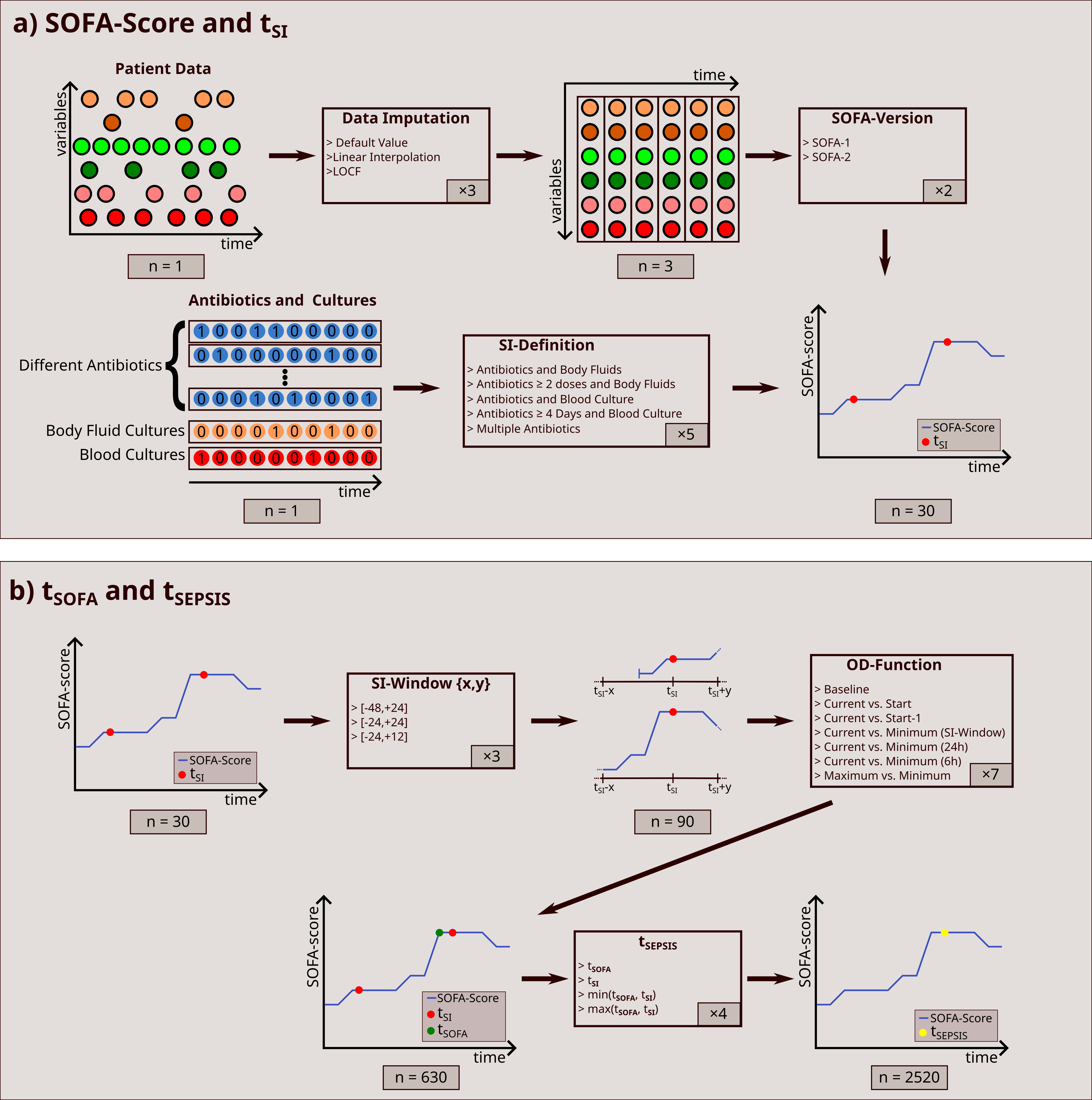}
    \caption{Dimensions of variation of Sepsis-3 definition: a) From fundamental clinical measurements (vital sign measurements, administration of antibiotics and laboratory values and microbiological test results for patients) to varying implementations of SOFA and suspected infection (SI); b) Varying derived measurements of Sepsis-Onset ($t_\text{SEPSIS}$) from time of suspected infection ($t_\text{SI}$) and time of organ dysfunction ($t_\text{SOFA}$). A fully crossed design yields 2,520 different implementation variants of Sepsis-3.}
    \label{fig:sepsis_flowchart}
\end{figure}

 We analyze Sepsis-3 from the perspective of measuring models~\cite{Balzer:92,BalzerBrendel:19}, which distinguish fundamental measurements from derived measurement functions and view measurement as computing a target function from other, given function values according to a mathematical model. A measuring model requires that the target quantity be uniquely determined by the fundamental measurements, derived functions, and governing axioms. For Sepsis-3, the fundamental measurements are physiological and laboratory variables recorded in the ICU; the derived functions include Sequential [Sepsis-related] Organ Failure Assessment (SOFA) scores~\cite{VincentETAL:96,RanzaniETAL:25} and suspected infection~\cite{SeymourETAL:16}; and the axioms specify the computation of suspected infection time ($t_{\text{SI}}$), organ dysfunction time ($t_{\text{SOFA}}$), and ultimately sepsis onset ($t_\text{SEPSIS}$) (Figure~\ref{fig:sepsis_flowchart}). This perspective distinguishes two sources of measurement variability: random fluctuations of fundamental clinical measurements, as considered in classical test theory~\cite{LordNovick:68}, and variability arising from different implementations of derived functions and alternative interpretations of the Sepsis-3 axioms. The latter is the focus of this study.

We identified implementation differences reported in 30 publications and grouped them into six dimensions of variation (Table~\ref{tab:sepsis_vars}). Using linear mixed-effects models (LMEMs) ~\cite{SearleETAL:92,McCullochSearle:01}, we performed a variance component analysis while holding the underlying clinical measurements constant. A comparison of Sepsis-3 implementation variants with each other across three datasets shows that the dominant sources of variability are the definition of suspected infection, followed by sepsis onset and organ dysfunction, whereas the version of SOFA, the definition of the suspected infection window, and the data imputation method contribute comparatively little (Tables~\ref{tab:inter_def_umm}, \ref{tab:inter_def_mimic}, and \ref{tab:inter_def_eicu}). The same ranking is observed when comparing Sepsis-3 implementations with expert-generated ground truth labels (Table~\ref{tab:Def_gold_scores_umm}). Our first main finding is therefore that, from the perspective of measurement theory,  Sepsis-3 is an inconsistent measuring model whose implementation choices introduce substantial measurement variability. As a result, published AI studies are often not directly comparable, even when they claim to implement the same consensus definition and use identical fundamental EHR inputs.

Furthermore, we demonstrate that this measurement variability propagates to machine learning. Under our experimental settings, models trained on Sepsis-3 labels significantly underperform models trained on expert annotations when evaluated against ground truth labels by up to 18 AUROC points and up to 13 F1 points. We show that the gap in prediction performance can be narrowed to 3 AUROC points and 2 F1 points by aligning Sepsis-3 implementations to expert labels according to their similarity. However, the Sepsis-3 implementations that best align to our expert labels are the ones that determine sepsis onset at the latest possible time, and are thus less suitable for early prediction. 

In sum, our experiments show that there is no universally optimal implementation of Sepsis-3. Instead, the preferred implementation depends on the site-specific ground truth that determines the prediction target, and on the intended prediction task, such as early prediction, mortality analysis, or phenotyping. This observation likely extends to other early disease prediction tasks using consensus-derived labels, and echoes Cabitza et al.'s argument that variability is a structural feature of medicine rather than an exception~\cite{CabitzaETAL:26}. We therefore argue that the priority should be transparent reporting of implementations of consensus definitions and their alignments with site-specific expert labels, together with open sharing of code and data, to ensure the reproducibility and comparability of AI research on early disease prediction.

\section*{Sepsis-3: Definition and Variations}
The Sepsis-3 consensus definition specifies sepsis as follows: "Sepsis should be defined as a life-threatening organ dysfunction caused by a dysregulated host response to infection. For clinical operationalization, organ dysfunction can be represented by an increase in the Sequential [Sepsis-related] Organ Failure Assessment (SOFA) score of 2 points or more [...]. Suspected infection could be defined as the concomitant administration of oral or parenteral antibiotics and sampling of body fluid cultures [...]"\cite{SingerETAL:16}
Although this definition appears clear at the textual level, a considerable variation in the precise implementation of the definition can be found in research works describing the data labeling procedure for machine learning experiments. We conducted a literature analysis based on four articles\cite{MoorETAL:21,ShanmugamETAL:25, IslamETAL:23, LiETAL:25_sepsis} reviewing research on early prediction of sepsis. Of the 68 publications identified, 30 were included in this study; the remainder either used the Sepsis-2 definition or lacked a sufficiently detailed description of their Sepsis-3 implementation to be classified. We categorized implementation variants along six dimensions (see Table \ref{tab:sepsis_vars}): SOFA-Version, Data-Imputation, SI-Definition, SI-Window, OD-Function, and Sepsis-Onset.
Each component of variation can be understood either as a derived measurement function (Data-Imputation, SOFA, SI) or as an axiom of the Sepsis-3 measuring model (the determination of Sepsis-Onset from an OD event within an SI-Window). These components can be combined freely, yielding 2,520 distinct implementations of Sepsis-3 in a fully crossed design. The definition and variation of these components are illustrated graphically in Figure \ref{fig:sepsis_flowchart} and detailed below.

\paragraph{Data-Imputation}
Various approaches can be used to address missing values in patient data. Default value imputation involves entering a standard medical value for missing measurements \cite{AlrawashdehETAL:24,An_TranETAL:23, RosnatiETAL:21,GholamzadehETAL:23}. Linear interpolation involves interpolating between the two nearest known values \cite{AlrawashdehETAL:24,StricklerETAL:23}. With the Last Observation Carried Forward (LOCF) method, the last observed value is re-entered until a new value is observed \cite{AlrawashdehETAL:24, Barton:19, ShashikumarETAL:17:2, AlamETAL:23,LiETAL:23_sep, ShashikumarETAL:21}.

\paragraph{SOFA-Version}
The SOFA score assesses the function of six organ systems: the respiratory system, the coagulation system, the liver, the cardiovascular system, the central nervous system, and the renal system. Each organ system is assigned a score of 0 to 4, with a higher score indicating a worse condition. A healthy patient has a SOFA score of zero. The total SOFA score is calculated by taking the worst (highest) score for each system over the preceding 24 hours and summing the individual organ system scores. All papers examined used the original SOFA score \cite{VincentETAL:96}; for completeness, the updated SOFA-2 variant \cite{RanzaniETAL:25} was also included in our analysis. In the following, we refer to the original version as SOFA-1.

\paragraph{SI-Definition}
The SI-Definition specifies the criteria for determining the time point at which a patient's clinical data indicate suspicion of infection ($t_{\text{SI}}$). With one exception, this is determined by identifying either a body fluid culture taken followed by antibiotic prescription within 72 hours, or antibiotic prescription followed by a body fluid culture within 24 hours. The various definitions differ in how strictly they interpret the terms "prescribed antibiotics" and "body fluid cultures." The original Sepsis-3 definition contains no such restrictions \cite{AlrawashdehETAL:24,SingerETAL:16,RanzaniETAL:25,SeymourETAL:16, FangETAL:22,KomorowskiMattieu:18,LindnerETAL:22, MoorETAL:20, Barton:19, DesautelsETAL:16, HenryETAL:19, An_TranETAL:23,LiETAL:23_sep, RosnatiETAL:21}. A stricter definition requires at least two doses of antibiotics to rule out prophylactic administration \cite{ValikETAL:23, AlamETAL:23}. Another definition restricts the qualifying body fluids to blood cultures only\cite{NematiETAL:18, ShashikumarETAL:17:1, ShashikumarETAL:17:2, ShashikumarETAL:19, KimETAL:23}. The strictest definition restricts both criteria: antibiotics count only if subsequently administered for at least four consecutive days, and only blood cultures qualify as body fluid cultures \cite{AlrawashdehETAL:24, ReynaETAL:19, CohenETAL:24, HenryETAL:19, WardiETAL:21, ShashikumarETAL:21, GholamzadehETAL:23, StricklerETAL:23}. Finally, a definition primarily used when no data on body fluid cultures are available characterizes suspected infection as the administration of at least two different types of antibiotics within 24 hours \cite{MoorETALPredicting:23}.

\paragraph{SI-Window}
The SI-Window is the time interval $[x, y]$ around the suspected infection time $t_{\text{SI}}$ within which organ dysfunction is assessed. The two most commonly cited ranges in the literature are $[-48, +24]$
\allowbreak\cite{SingerETAL:16,SeymourETAL:16,MoorETAL:20,FangETAL:22,KomorowskiMattieu:18, LindnerETAL:22, ShashikumarETAL:17:1, ShashikumarETAL:17:2, KimETAL:23, AlamETAL:23, DesautelsETAL:16, HenryETAL:19,An_TranETAL:23,LiETAL:23_sep, RosnatiETAL:21,ShashikumarETAL:21} and $[-12, +24]$\cite{NematiETAL:18, ReynaETAL:19, CohenETAL:24, ShashikumarETAL:19, WardiETAL:21,GholamzadehETAL:23,StricklerETAL:23} hours, though $[-12, +12]$\cite{AlrawashdehETAL:24} hours is also occasionally used.

\paragraph{OD-Function}
The OD-Function is a Boolean function that indicates whether a patient is 
suspected of having organ dysfunction at a given time. This is usually 
determined by checking whether the SOFA score has increased by at least two 
points between the current time point and a reference time point. 
Alternatively, one version of the OD-Function assumes organ dysfunction to be 
present whenever the SOFA score itself is two or higher 
\cite{SeymourETAL:16, MIMIC-Code}. The definitions based on a two-point (or 
greater) change in SOFA score differ in their choice of reference time point. 
In two definitions, the reference is either the start of the SI-Window 
$(t_{\text{SI}} - x)$ \cite{BennettETAL:23, CohenETAL:24, DesautelsETAL:16, 
An_TranETAL:23} or one hour earlier $(t_{\text{SI}} - x - 1)$ 
\cite{AlamETAL:23}. In three other definitions, no fixed time point serves as 
the reference; instead, the minimum SOFA score within a specified timeframe is 
used. In one definition, this timeframe spans from the start of the SI-Window 
to the time point under consideration \cite{BennettETAL:23, MoorETAL:20, 
RosnatiETAL:21}. In the others, it spans a 6-hour \cite{ShashikumarETAL:19} or 
24-hour \cite{BennettETAL:23, ReynaETAL:19, KimETAL:23, GholamzadehETAL:23, 
StricklerETAL:23} window preceding the time point under consideration. For all 
these definitions, the unique $t_{\text{SOFA}}$ within an SI-Window is defined by the earliest time point at which the OD-Function is true. This is calculated as follows:
\begin{equation}
     t_{\text{SOFA}} = \min\limits_{t \in [t_{\text{SI}}-x,\, t_{\text{SI}}+y]} f(t, t_{\text{SI}}, x, y) \\
    \text{ with } \quad f(t, t_{\text{SI}}, x, y) = \begin{cases}
                                                t        & \text{if } \text{OD-Function}(t, t_{\text{SI}}, x, y) \text{ is true }\\
                                                \infty   & \text{else }
                                            \end{cases}
\end{equation}

This formula does not apply to the definition in which organ dysfunction within the SI-Window is determined by comparing the maximum SOFA score in the window spanning $t_{\text{SI}}$ to the end of the SI-Window with the minimum SOFA score in the window spanning the start of the SI-Window to $t_{\text{SI}}$\cite{FangETAL:22}. For this definition, $t_{\text{SOFA}}$ is calculated as the point in time after $t_{SI}$ at which the SOFA score reaches its maximum within the SI-Window:
\begin{equation}
    t_{\text{SOFA}} = \begin{cases}
        \argmax\limits_{t \in [t_{\text{SI}},\, t_{\text{SI}}+y]} SOFA_t &\text{if } \text{OD-Function}(t, t_{\text{SI}}, x, y) \text{ is true }\\
        \infty &\text{else }
    \end{cases}
\end{equation}

\paragraph{Sepsis-Onset}
To determine the sepsis onset time, $t_{\text{SEPSIS}}$, one must decide whether it should coincide with the time of suspected infection, $t_{\text{SI}}$~\cite{KomorowskiMattieu:18,LindnerETAL:22,NematiETAL:18,CohenETAL:24,ShashikumarETAL:17:1,ShashikumarETAL:17:2,AlamETAL:23,ShashikumarETAL:21}, the time of organ dysfunction, $t_{\text{SOFA}}$~\allowbreak\cite{MoorETAL:20,BennettETAL:23,NematiETAL:18,CohenETAL:24,ValikETAL:23,KimETAL:23,DesautelsETAL:16,An_TranETAL:23,RosnatiETAL:21}, or the earlier~\allowbreak\cite{NematiETAL:18,ReynaETAL:19,CohenETAL:24,ShashikumarETAL:19,LiETAL:23_sep,WardiETAL:21,GholamzadehETAL:23} or later~\cite{Barton:19} of the two.

\begin{table}
    \centering
    \small
    \setlength{\tabcolsep}{6pt}
    \renewcommand{\arraystretch}{1.2}
    \begin{tabular}{@{} >{\raggedright\arraybackslash}m{2.5cm} >{\raggedright\arraybackslash}p{10.7cm} @{}}
    \toprule
    \textbf{Component} & \textbf{Variations} \\
    \midrule

    SOFA-Version &
      \begin{tabular}[c]{@{}p{\linewidth}@{}}
        SOFA-1 \cite{SingerETAL:16} \\[2pt]
        SOFA-2 \cite{RanzaniETAL:25}
      \end{tabular} \\
    \midrule

    Data-Imputation &
      \begin{tabular}[c]{@{}p{\linewidth}@{}}
        Default Value \cite{AlrawashdehETAL:24,An_TranETAL:23,RosnatiETAL:21,GholamzadehETAL:23} \\[2pt]
        Linear Interpolation \cite{AlrawashdehETAL:24,StricklerETAL:23} \\[2pt]
        LOCF \cite{AlrawashdehETAL:24,Barton:19,ShashikumarETAL:17:2,AlamETAL:23,LiETAL:23_sep,ShashikumarETAL:21}
      \end{tabular} \\
    \midrule

    SI-Definition &
      \begin{tabular}[c]{@{}p{\linewidth}@{}}
        Antibiotics and Body Fluids \cite{AlrawashdehETAL:24,SingerETAL:16,RanzaniETAL:25,SeymourETAL:16,FangETAL:22,KomorowskiMattieu:18,LindnerETAL:22,MoorETAL:20,Barton:19,DesautelsETAL:16,HenryETAL:19,An_TranETAL:23,LiETAL:23_sep,RosnatiETAL:21} \\[2pt]
        Antibiotics $\geq 2$ Doses and Body Fluids \cite{ValikETAL:23,AlamETAL:23} \\[2pt]
        Antibiotics and Blood Culture \cite{NematiETAL:18,ShashikumarETAL:17:1,ShashikumarETAL:17:2,ShashikumarETAL:19,KimETAL:23} \\[2pt]
        Antibiotics $\geq 4$ Days and Blood Culture \cite{AlrawashdehETAL:24,ReynaETAL:19,CohenETAL:24,HenryETAL:19,WardiETAL:21,ShashikumarETAL:21,GholamzadehETAL:23,StricklerETAL:23} \\[2pt]
        Multiple Antibiotics \cite{MoorETALPredicting:23}
      \end{tabular} \\
    \midrule

    SI-Window $[x,y]$ &
      \begin{tabular}[c]{@{}p{\linewidth}@{}}
        $[-48,+24]$ \cite{SingerETAL:16,SeymourETAL:16,MoorETAL:20,FangETAL:22,KomorowskiMattieu:18,LindnerETAL:22,ShashikumarETAL:17:1,ShashikumarETAL:17:2,KimETAL:23,AlamETAL:23,DesautelsETAL:16,HenryETAL:19,An_TranETAL:23,LiETAL:23_sep,RosnatiETAL:21,ShashikumarETAL:21} \\[2pt]
        $[-24,+24]$ \cite{AlrawashdehETAL:24} \\[2pt]
        $[-24,+12]$ \cite{NematiETAL:18,ReynaETAL:19,CohenETAL:24,ShashikumarETAL:19,WardiETAL:21,GholamzadehETAL:23,StricklerETAL:23}
      \end{tabular} \\
    \midrule

    OD-Function &
      \begin{tabular}[c]{@{}p{\linewidth}@{}}
        Baseline: $\text{SOFA}_t \geq 2$ \cite{SeymourETAL:16,MIMIC-Code} \\[2pt]
        Current vs.\ Start: $(\text{SOFA}_t - \text{SOFA}_{t_{\text{SI}}-x}) \geq 2$ \cite{BennettETAL:23,CohenETAL:24,DesautelsETAL:16,An_TranETAL:23} \\[2pt]
        Current vs.\ Start$-1$: $(\text{SOFA}_t - \text{SOFA}_{t_{\text{SI}}+x-1}) \geq 2$ \cite{AlamETAL:23} \\[2pt]
        Current vs.\ Minimum (SI-window): $\bigl(\text{SOFA}_t - \min_{[t_{\text{SI}}+x,\,t]}\text{SOFA}\bigr) \geq 2$ \cite{BennettETAL:23,MoorETAL:20,RosnatiETAL:21} \\[2pt]
        Current vs.\ Minimum (24\,h): $\bigl(\text{SOFA}_t - \min_{[t-24,\,t]}\text{SOFA}\bigr) \geq 2$ \cite{BennettETAL:23,ReynaETAL:19,KimETAL:23,GholamzadehETAL:23,StricklerETAL:23} \\[2pt]
        Current vs.\ Minimum (6\,h): $\bigl(\text{SOFA}_t - \min_{[t-6,\,t]}\text{SOFA}\bigr) \geq 2$ \cite{ShashikumarETAL:19} \\[2pt]
        Maximum vs.\ Minimum: $\max_{[t_{\text{SI}},\,t_{\text{SI}}+y]}\text{SOFA} - \min_{[t_{\text{SI}}+x,\,t_{\text{SI}}]}\text{SOFA} \geq 2$ \cite{FangETAL:22}
      \end{tabular} \\
    \midrule

    Sepsis-Onset &
      \begin{tabular}[c]{@{}p{\linewidth}@{}}
        $t_{\text{SOFA}}$ \cite{MoorETAL:20,BennettETAL:23,NematiETAL:18,CohenETAL:24,ValikETAL:23,KimETAL:23,DesautelsETAL:16,An_TranETAL:23,RosnatiETAL:21} \\[2pt]
        $t_{\text{SI}}$ \cite{KomorowskiMattieu:18,LindnerETAL:22,NematiETAL:18,CohenETAL:24,ShashikumarETAL:17:1,ShashikumarETAL:17:2,AlamETAL:23,ShashikumarETAL:21} \\[2pt]
        $\min(t_{\text{SOFA}}, t_{\text{SI}})$ \cite{NematiETAL:18,ReynaETAL:19,CohenETAL:24,ShashikumarETAL:19,LiETAL:23_sep,WardiETAL:21,GholamzadehETAL:23} \\[2pt]
        $\max(t_{\text{SOFA}}, t_{\text{SI}})$ \cite{Barton:19}
      \end{tabular} \\

    \bottomrule
    \end{tabular}
    \caption{Implementation variants of Sepsis-3 found in the literature.}
    \label{tab:sepsis_vars}
\end{table}

\section*{Experiment 1: Inter-Definition Comparison}
The first experiment investigates whether different Sepsis-3 implementation variants reported in the literature produce different sepsis labels and identifies which components of the definition contribute most to this variability. Each implementation is used to annotate patients in the MIMIC-3, eICU, and SepsisExp datasets. In the specific case of eICU, only implementations that use \textit{Multiple Antibiotics} as the SI-Definition can be used for annotation, as eICU does not have sufficient data on body fluid cultures\cite{MoorETALPredicting:23}. The resulting labelings are compared using an adapted version of the evaluation method by Lindner et al.~\cite{LindnerETAL:22}. This method converts the Onset-Time pairs into a contingency table, from which sensitivity, specificity, Matthews correlation coefficient (MCC), and F1 score are calculated. Additionally, the smoothed cosine similarity between the Onset vectors is computed, yielding pairwise comparison metrics for all implementation variants. For each implementation variant, we then used an LMEM to assess how strongly it differed from all other implementation variants, based on these comparison metrics. The components of the other implementation variants were treated as random effects, and the comparison metrics served as the response variable. Intuitively, this approach uses the random-effects structure to attribute variation in the comparison metrics to individual Sepsis-3 components. Finally, the variance components are averaged across models to quantify the overall contribution of each definition component to labeling variability.

\subsection*{Results}
Tables \ref{tab:inter_def_umm}, \ref{tab:inter_def_mimic} and \ref{tab:inter_def_eicu} describe the percentage contributions of the individual implementation components to the variance of the various metrics for the SepsisExp, MIMIC-3 and eICU datasets, averaged across all fitted LMEMs.

For the SepsisExp dataset, the SI-Definition is the dominant source of variability, accounting for an average of $49.97\%$ of the variance across all metrics. Sepsis-Onset and the OD-Function are the next largest contributors, although their ranking depends on the metric. Specificity is an exception: the contribution of Sepsis-Onset drops to $3.01\%$, while the OD-Function increases to $37.91\%$. Data-Imputation contributes little variance ($\leq1.55\%$), and SOFA type and SI-Window have only minor effects (Table~\ref{tab:inter_def_umm}).

\begin{table}[htbp]
\centering
\resizebox{\textwidth}{!}{%
\begin{tabular}{l rrrrr}
\toprule
Variance Component & Sensitivity $ \sigma^2$ (\%) & Specificity $ \sigma^2$ (\%) & MCC  $ \sigma^2$ (\%)& F1  $ \sigma^2$ (\%)& Cosine Sim. $ \sigma^2$ (\%)\\
\midrule
SI-Definition   & $62.60 \mathit{\pm 15.64}$ & $44.80 \mathit{\pm 20.39}$ & $48.84 \mathit{\pm 14.14}$ & $50.70 \mathit{\pm 12.18}$ & $42.93 \mathit{\pm 11.75}$ \\
Sepsis-Onset    & $7.60  \mathit{\pm 4.94}$  & $3.01  \mathit{\pm 4.75}$  & $11.05 \mathit{\pm 7.33}$  & $8.92  \mathit{\pm 5.43}$  & $20.29 \mathit{\pm 11.43}$ \\
OD-Function     & $8.84  \mathit{\pm 8.03}$  & $37.91 \mathit{\pm 13.95}$ & $12.88 \mathit{\pm 6.56}$  & $15.58 \mathit{\pm 8.03}$  & $9.46  \mathit{\pm 7.23}$  \\
SOFA-Version       & $2.90  \mathit{\pm 2.71}$  & $0.92  \mathit{\pm 0.93}$  & $5.22  \mathit{\pm 4.04}$  & $3.84  \mathit{\pm 3.13}$  & $4.05  \mathit{\pm 3.83}$  \\
SI-Window       & $0.86  \mathit{\pm 1.39}$  & $5.12  \mathit{\pm 2.76}$  & $2.70  \mathit{\pm 2.50}$  & $2.25  \mathit{\pm 2.37}$  & $1.15  \mathit{\pm 1.55}$  \\
Data-Imputation & $1.21  \mathit{\pm 1.45}$  & $0.40  \mathit{\pm 0.43}$  & $1.55  \mathit{\pm 1.29}$  & $1.20  \mathit{\pm 1.03}$  & $1.05  \mathit{\pm 1.18}$  \\
\midrule
Residual        & $15.98 \mathit{\pm 6.85}$  & $7.85  \mathit{\pm 6.95}$  & $17.78 \mathit{\pm 8.61}$  & $17.51 \mathit{\pm 8.01}$  & $21.06 \mathit{\pm 6.72}$  \\
\bottomrule
\end{tabular}
}
\caption{Inter-definition variance in \% ($\pm$ standard deviation) for the SepsisExp dataset.}
\label{tab:inter_def_umm}
\end{table}

Results for MIMIC-3 are similar, with the SI-Definition explaining an even larger share of the variance ($61.36\%$). Sepsis-Onset and the OD-Function again rank second and third, while specificity shows the same pattern of reduced onset variance ($2.62\%$) and increased OD variance ($25.46\%$). SOFA type, SI-Window, and Data-Imputation contribute little variance (Table~\ref{tab:inter_def_mimic}).

\begin{table}[htbp]
\centering
\resizebox{\textwidth}{!}{%
\begin{tabular}{l rrrrr}
\toprule
Variance Component & Sensitivity $ \sigma^2$ (\%) & Specificity $ \sigma^2$ (\%) & MCC $ \sigma^2$ (\%) & F1 $ \sigma^2$ (\%)& Cosine Sim. $ \sigma^2$ (\%)\\
\midrule
SI-Definition   & $65.75 \mathit{\pm 17.06}$ & $56.55 \mathit{\pm 18.09}$ & $61.25 \mathit{\pm 15.56}$ & $66.04 \mathit{\pm 14.05}$ & $57.21 \mathit{\pm 15.38}$ \\
Sepsis-Onset    & $6.98  \mathit{\pm 5.69}$  & $2.62  \mathit{\pm 3.49}$  & $8.73  \mathit{\pm 6.72}$  & $6.40  \mathit{\pm 5.21}$  & $13.06 \mathit{\pm 8.88}$  \\
OD-Function     & $7.79  \mathit{\pm 7.67}$  & $25.46 \mathit{\pm 10.67}$ & $8.69  \mathit{\pm 5.72}$  & $8.71  \mathit{\pm 6.02}$  & $6.68  \mathit{\pm 6.33}$  \\
SOFA-Version       & $1.14  \mathit{\pm 0.94}$  & $0.34  \mathit{\pm 0.44}$  & $2.02  \mathit{\pm 1.79}$  & $1.40  \mathit{\pm 1.27}$  & $1.54  \mathit{\pm 1.39}$  \\
Data-Imputation & $1.25  \mathit{\pm 1.71}$  & $1.14  \mathit{\pm 0.87}$  & $1.78  \mathit{\pm 1.59}$  & $1.29  \mathit{\pm 1.14}$  & $1.38  \mathit{\pm 1.65}$  \\
SI-Window       & $0.77  \mathit{\pm 1.18}$  & $2.38  \mathit{\pm 1.48}$  & $1.99  \mathit{\pm 2.25}$  & $1.58  \mathit{\pm 1.92}$  & $0.94  \mathit{\pm 1.23}$  \\
\midrule
Residual        & $16.32 \mathit{\pm 8.12}$  & $11.53 \mathit{\pm 7.96}$  & $15.55 \mathit{\pm 9.72}$  & $14.57 \mathit{\pm 9.40}$  & $19.18 \mathit{\pm 8.77}$  \\
\bottomrule
\end{tabular}
}
\caption{Inter-definition variance in \% ($\pm$ standard deviation) for the MIMIC-3 dataset.}
\label{tab:inter_def_mimic}
\end{table}
 
In eICU, where the SI-Definition is unavailable, Sepsis-Onset and the OD-Function become the dominant sources of variability. As in the other datasets, specificity is dominated by the OD-Function ($55.82\%$) rather than Sepsis-Onset ($15.22\%$). The remaining factors contribute slightly more variance than in SepsisExp and MIMIC-3 but remain secondary.

\begin{table}[htbp]
\centering
\resizebox{\textwidth}{!}{%
\begin{tabular}{l rrrrr}
\toprule
Variance Component & Sensitivity $ \sigma^2$ (\%) & Specificity $ \sigma^2$ (\%) & MCC $ \sigma^2$ (\%) & F1 $ \sigma^2$ (\%) & Cosine Sim. $ \sigma^2$ (\%)\\
\midrule
Sepsis-Onset    & $37.22 \mathit{\pm 21.43}$ & $15.22 \mathit{\pm 13.34}$ & $34.97 \mathit{\pm 20.29}$ & $33.57 \mathit{\pm 20.34}$ & $42.05 \mathit{\pm 25.08}$ \\
OD-Function     & $11.30 \mathit{\pm 8.71}$  & $55.82 \mathit{\pm 17.23}$ & $18.95 \mathit{\pm 9.87}$  & $22.69 \mathit{\pm 12.23}$ & $10.50 \mathit{\pm 6.84}$  \\
SOFA-Version       & $8.71  \mathit{\pm 12.40}$ & $3.54  \mathit{\pm 3.89}$  & $8.99  \mathit{\pm 7.71}$  & $8.51  \mathit{\pm 7.02}$  & $7.05  \mathit{\pm 10.23}$ \\
Data-Imputation & $5.17  \mathit{\pm 7.53}$  & $5.40  \mathit{\pm 3.67}$  & $4.24  \mathit{\pm 4.09}$  & $4.54  \mathit{\pm 4.18}$  & $4.19  \mathit{\pm 6.35}$  \\
SI-Window       & $2.34  \mathit{\pm 3.15}$  & $4.48  \mathit{\pm 3.04}$  & $6.08  \mathit{\pm 6.19}$  & $6.17  \mathit{\pm 6.19}$  & $2.72  \mathit{\pm 3.43}$  \\
\midrule
Residual        & $35.26 \mathit{\pm 8.44}$  & $15.54 \mathit{\pm 6.85}$  & $26.77 \mathit{\pm 7.78}$  & $24.52 \mathit{\pm 8.63}$  & $33.50 \mathit{\pm 12.47}$ \\
\bottomrule
\end{tabular}
}
\caption{Inter-definition variance in \% ($\pm$ standard deviation) for the eICU dataset. SI-Definition is not applicable for eICU.}
\label{tab:inter_def_eicu}
\end{table}

Overall, the SI-Definition is the primary source of variability whenever available, followed by Sepsis-Onset and the OD-Function. Across all datasets, specificity consistently shifts variance from Sepsis-Onset to the OD-Function, while SOFA type, Data-Imputation, and SI-Window contribute only marginally.

\subsection*{Discussion}
The results of Experiment 1 confirm the findings of Cohen et al.~\cite{CohenETAL:24} that indicate that the choice of the Sepsis-Onset definition induces considerable variation in the resulting annotations, which consequently affects any predictive model trained on them. They also confirm the findings of Alrawashdeh et al.~\cite{AlrawashdehETAL:24} that Data-Imputation methods have negligible impact on Sepsis-3 labeling, as reflected by their consistently low variance across datasets.

Beyond these results, our analysis shows that SI-Definition and OD-Function contribute at least as much variance as Sepsis-Onset, suggesting that these components likewise have a substantial impact on sepsis prediction models, as demonstrated in Experiment 3. In contrast, the two SOFA variants contribute little variance despite SOFA-2 generally being regarded as superior to SOFA-1 for mortality prediction in ICUs~\cite{RanzaniETAL:25}.

Overall, Experiment 1 identifies SI-Definition, OD-Function, and Sepsis-Onset as the primary sources of variability across Sepsis-3 implementations. However, it does not address whether this variability persists when comparing Sepsis-3 labels with expert annotations or what it implies for the suitability of Sepsis-3 as a substitute for expert labels. These questions are examined in Experiment 2.

\section*{Experiment 2: Sepsis-3 Compared to Ground Truth}
Experiment 2 has two objectives: (1) to determine whether the variability observed in Experiment 1 persists when Sepsis-3 implementations are compared with expert labels rather than with each other, and (2) to identify implementation variants that most closely match expert annotations. We use the SepsisExp dataset, which contains expert-generated Sepsis-Onset labels collected from senior ICU physicians at UMM Mannheim~\cite{SchamoniETAL:22,LindnerETAL:22}. These labels represent site-specific clinical expertise and were generated with high inter-rater reliability (Krippendorff's $\alpha = 0.94$; see Lindner et al.~\cite{LindnerETAL:22}). The goal of Experiment~2 is not external validation against an absolute gold standard, but to provide a stable clinical reference point to assess the labeling variation of different Sepsis-3 implementations.

All patients were labeled using the different implementation variants, and Sensitivity, Specificity, MCC, and F1 were computed against the expert labels. LMEMs were fitted for each metric. The same analysis was performed on eICU using ICD-based labels. Since ICD-based labels are not as reliable as expert annotations\cite{RamanathanETAL:14,IwashynaETAL:14,JolleyETAL:15}, the results are reported in the Supplementary Information.

As in Experiment 1, we use the LMEMs to quantify the contribution of each implementation component to the observed variance (Table~\ref{tab:Def_gold_scores_umm}). We further analyze the model intercepts and best linear unbiased predictors (BLUPs) to assess the overall agreement of Sepsis-3 with expert labels and the influence of individual components (Table~\ref{tab:blup_means}). 

\subsection*{Results}
The variance patterns for sensitivity and F1 are nearly identical: SI-Definition is the dominant source of variability, followed by Sepsis-Onset and the OD-Function. As in Experiment 1, SI-Window, SOFA-Version, and Data-Imputation contribute only negligible variance. The same holds for specificity and MCC, although the relative importance of the three major components differs. For specificity, the variance contribution of Sepsis-Onset drops to just $0.69\%$, while for MCC the SI-Definition contributes only $2.43\%$. In both cases, the reduced contribution of one major component is compensated by increased contributions from the other two (Table~\ref{tab:Def_gold_scores_umm}).

\begin{table}[htbp]
\centering
\resizebox{\textwidth}{!}{%
\begin{tabular}{l rrrr}
\toprule
Variance Component & Sensitivity $ \sigma^2$ (\%) & Specificity $ \sigma^2$ (\%) & MCC $ \sigma^2$ (\%) & F1 $ \sigma^2$ (\%) \\
\midrule
SI-Definition   & 57.4640 & 61.6913 &  2.4300 & 36.8503 \\
Sepsis-Onset    & 15.1026 &  0.6910 & 39.2570 & 28.3944 \\
OD-Function     &  9.2877 & 30.2390 & 23.2796 & 10.1391 \\
SI-Window       &  1.3900 &  3.7870 &  2.1764 &  0.1848 \\
SOFA-Version       &  0.0105 &  0.0890 &  0.5153 &  0.0707 \\
Data-Imputation &  0.2306 &  0.3963 &  0.0537 &  0.0665 \\
\midrule
Residual        & 16.5146 &  3.1065 & 32.2881 & 24.2941 \\
\bottomrule
\end{tabular}
}
\caption{Variance in matching SepsisExp ground truth labels  in \%.}
\label{tab:Def_gold_scores_umm}
\end{table}

The model intercepts ($\beta_0$) in Table~\ref{tab:blup_means} reflect the average agreement of Sepsis-3 implementations with expert labels. Specificity shows good agreement (80\%), whereas sensitivity (19.7\%) and F1 (21.1\%) indicate only modest agreement, and MCC (-0.2\%) indicates virtually none.

Among SI-Definition variants, improvements in sensitivity are generally offset by reductions in specificity, resulting in only small differences in MCC. The \textit{Antibiotics $\geq$ 2 Doses and Body Fluids} and \textit{Antibiotics and Body Fluids} variants perform best for sensitivity (+6\% both) and F1 (+2.7\% and +2.4\%), while \textit{Multiple Antibiotics} achieves the highest specificity (+7.3\%).

Differences between Sepsis-Onset variants are negligible for specificity ($\leq1\%$), while either $t_{\text{SI}}$ or $\max(t_{\mathrm{SOFA}},t_{\text{SI}})$ performs best for the remaining metrics. No OD-Function variant is consistently superior: \textit{Maximum vs.\ Minimum} performs best for MCC and F1, \textit{Current vs.\ Start} for specificity, and \textit{Baseline} for sensitivity, although it substantially reduces the other metrics. SI-Window, SOFA-Version, and Data-Imputation have negligible effects, changing intercepts by less than 1\%.

\begin{table}[htbp]
\centering
\resizebox{\textwidth}{!}{%
\begin{tabular}{l rrrr}
\toprule
& \multicolumn{1}{c}{Sensitivity} & \multicolumn{1}{c}{Specificity} & \multicolumn{1}{c}{MCC} & \multicolumn{1}{c}{F1} \\
& \multicolumn{1}{c}{($\beta_0= 0.1968$)} & \multicolumn{1}{c}{($\beta_0=0.8000$)} & \multicolumn{1}{c}{($\beta_0=-0.0024$)} & \multicolumn{1}{c}{($\beta_0=0.2113$)} \\
\midrule
% ---- SI-Definition ----
\multicolumn{5}{l}{\textbf{SI-Definition}} \\
Antibiotics and Body Fluids with Antibiotics $\geq2$ doses &  0.05970 & $-$0.05521 &  0.00505 &  0.02768 \\
Antibiotics and Body Fluids                                &  0.06189 & $-$0.06379 & $-$0.00092 &  0.02476 \\
Antibiotics and Blood Culture                    & $-$0.00138 &  0.00340 &  0.00261 &  0.00816 \\
Antibiotics $\geq4$ Days and Blood Culture          & $-$0.03858 &  0.04289 &  0.00550 & $-$0.01170 \\
Multiple Antibiotics                             & $-$0.08163 &  0.07272 & $-$0.01224 & $-$0.04890 \\
\midrule
% ---- t_sepsis ----
\multicolumn{5}{l}{\textbf{t\textsubscript{SEPSIS}}}\\
$t_{\text{SI}}$                &  0.03139 & $-$0.00731 &  0.02398 &  0.02411 \\
$max(t_{\text{SOFA}}, t_{\text{SI}})$ &  0.02345 &  0.00222 &  0.02734 &  0.02382 \\
$min(t_{\text{SOFA}}, t_{\text{SI}})$ & $-$0.02404 & $-$0.00233 & $-$0.02762 & $-$0.02387 \\
$t_{\text{SOFA}}$              & $-$0.03080 &  0.00742 & $-$0.02370 & $-$0.02406 \\
\midrule
% ---- OD-Function ----
\multicolumn{5}{l}{\textbf{OD-Function}} \\
Maximum vs.\ Minimum        &  0.01181 &  0.01071 &  0.02406 &  0.02138 \\
Current vs.\ Minimum (SI-Window)       &  0.01125 &  0.00157 &  0.01231 &  0.01420 \\
Current vs.\ Minimum (24h)  &  0.02138 & $-$0.01858 &  0.00060 &  0.01089 \\
Current vs.\ Start-1   & $-$0.02607 &  0.03322 &  0.00666 & $-$0.00520 \\
Current vs.\ Start          & $-$0.02795 &  0.03417 &  0.00558 & $-$0.00689 \\
Current vs.\ Minimum (6h)   & $-$0.02280 &  0.02369 & $-$0.00100 & $-$0.00746 \\
Baseline     &  0.03239 & $-$0.08478 & $-$0.04821 & $-$0.02691 \\
\midrule
% ---- SI-Window ----
\multicolumn{5}{l}{\textbf{SI-Window}} \\
{[}-24, +24{]} &  0.00044 &  0.00259 &  0.00365 &  0.00213 \\
{[}-48, +24{]} &  0.00940 & $-$0.01591 & $-$0.00800 & $-$0.00012 \\
{[}-24, +12{]} & $-$0.00984 &  0.01332 &  0.00435 & $-$0.00201 \\
\midrule
% ---- SOFA-Version ----
\multicolumn{5}{l}{\textbf{SOFA-Version}} \\
SOFA-2 &  0.00040 &  0.00158 &  0.00235 &  0.00087 \\
SOFA-1   & $-$0.00040 & $-$0.00158 & $-$0.00235 & $-$0.00087 \\
\midrule
% ---- Data-Imputation ----
\multicolumn{5}{l}{\textbf{Data-Imputation}} \\
Default Value Imputation          &  0.00290 & $-$0.00366 & $-$0.00064 &  0.00080 \\
Last Observation Carried Forward  &  0.00139 & $-$0.00172 & $-$0.00031 &  0.00047 \\
Linear Interpolation              & $-$0.00429 &  0.00538 &  0.00095 & $-$0.00128 \\
\bottomrule
\end{tabular}%
}
\caption{Impact of individual implementation variants on the BLUP results compared to the ground truth of the SepsisExp dataset. The intercepts of the linear mixed-effects model are denoted by $\beta_0$.}
\label{tab:blup_means}
\end{table}

\subsection*{Discussion} 
Experiment~2 confirms the findings of Experiment~1: SI-Definition, Sepsis-Onset, and the OD-Function account for most of the variance, whereas SI-Window, SOFA type, and Data-Imputation have negligible effects. Although SOFA-2 consistently outperforms SOFA-1, the improvement is minimal.

The opposing effects of SI-Definition variants on sensitivity and specificity, with little change in MCC, indicate that they mainly alter the number of positive labels rather than their agreement with expert annotations. In contrast, OD-Functions that diagnose organ failure at a SOFA score of $\geq 2$ (baseline) align worse with expert labels than definitions that consider organ failure to be an increase in the SOFA score from $\geq 2$. Among them, the \textit{Maximum vs.\ Minimum} variant is a strong candidate, achieving the highest MCC and F1.

Sepsis-Onset primarily affects sensitivity, MCC, and F1. This is because it determines whether a true sepsis case counts as correctly detected, meaning whether it falls within the appropriate time window. It has little influence on specificity, since specificity only measures whether non-sepsis patients are correctly identified as such, which is independent of the onset. While $t_{\text{SI}}$ and $\max(t_{\text{SOFA}},t_{\text{SI}})$ agree best with expert labels, the latter is less suitable for prediction because it labels sepsis at the latest possible time. For predictive modeling, $\min(t_{\text{SOFA}},t_{\text{SI}})$ is therefore preferable.

Overall, Experiment~2 shows that Sepsis-3 agrees only weakly with expert diagnoses, mainly due to its low sensitivity. Moreover, no implementation variant is universally optimal: the best choice depends on the intended application. If the labelings are to be used to train a prediction model $\min(t_{\text{SOFA}}, t_{\text{SI}})$ is the variant of choice. If patients are to be labeled for phenotype\cite{DingETAL:21:Pheno,ShahETAL:21:Pheno,SeymourETAL:19:Pheno, SharafoddiniETAL:21:Pheno} or mortality analysis\cite{RheeETAL:17:Mort, McCoyETAL:17:Mort}, then either $\max(t_{\text{SOFA}}, t_{\text{SI}})$ or $t_{\text{SI}}$ is the preferred option, as these are best suited to expert labelings.

In addition to the LMEM presented here, which models the variance components as independent random effects, we fitted a second LMEM that also included pairwise interactions between components. The results confirm the main findings, with SI-Definition, Sepsis-Onset, and OD-Function remaining the dominant sources of variability, and also show a pronounced interaction between the OD-Function and Sepsis-Onset. The corresponding results and a detailed discussion are provided in the Supplementary Information.

\section*{Experiment 3: Sepsis Prediction}
Building on the high variability observed in Experiment~2, Experiment~3 addresses two questions: (1) whether models trained on Sepsis-3 labels perform worse at predicting expert ground truth than models trained directly on expert labels, and (2) whether Sepsis-3 implementations that more closely match expert labels (measured in F1 score for matching SepsisExp labels, henceforth called Implementation F1) also yield better prediction performance. These questions are particularly relevant because Sepsis-3 labeling is far more scalable than expert annotation. If expert labels are unavailable, it is important to align the Sepsis-3 implementation to the site-specific expert labels by identifying the implementation variant that minimizes performance loss and to assess whether this loss is acceptable. To this end, prediction models were trained on the SepsisExp dataset, using ground truth labels and nine representative Sepsis-3 implementations, to predict sepsis six hours in advance. The prediction model is based on the transformer architecture of Staniek et al.~\cite{StaniekETAL:24mlhc}, which achieved state-of-the-art performance at the time of publication. 

The objective of Experiment~3 is not to maximize predictive performance, but to conduct an exemplary investigation on whether and how discrepancies between Sepsis-3 measurements and expert annotations can propagate into AI model training. To assess this, for each of the nine Sepsis-3 implementation variants and for the model trained on expert ground truth labels, ten prediction models were trained with different random seeds and evaluated on ten distinct balanced test sets. Across all test sets, the positive sepsis cases were held constant, while the negative cases were newly resampled for each set, yielding a total of 100 evaluations per annotation variant, thereby capturing variability arising from both model initialization and test set composition. For each of these test sets, an approximate randomization test~\cite{Noreen:89,ClarkETAL:11} was performed to determine whether the predictions of the models trained on a given Sepsis-3 implementation differed significantly from those of the model trained on expert ground truth labels.

\begin{table}[htbp]
\centering
\resizebox{\textwidth}{!}{%
\begin{tabular}{r l l l | c | c | c c}
\toprule
\# & SI-Definition & OD-Function & Sepsis-Onset & \# Sepsis Cases & Implementation & Prediction & Prediction  \\
& & & & (Train Data) & F1  & F1 & AUROC\\
\midrule
\multicolumn{4}{c|}{Ground-Truth} & 705 & --- & $0.78 \mathit{\pm 0.020}$ & $0.87 \mathit{\pm 0.014}$ \\
\midrule
1 & Multiple Antibiotics & Baseline & $\min(t_{\text{sofa}}, t_{\text{SI}})$ & 451 & 0.06 & $0.65 \mathit{\pm 0.049}$ & $0.69 \mathit{\pm 0.040}$ \\
2 & Antibiotics and Body Fluids & Baseline & $t_{\text{sofa}}$ & 713 & 0.11 & $0.73 \mathit{\pm 0.020}$& $0.81 \mathit{\pm 0.019}$ \\
3 & Multiple Antibiotics & Current vs.\ Minimum (24h) & $t_{\text{sofa}}$ & 403 & 0.13 & $0.66 \mathit{\pm 0.060}$ & $0.70 \mathit{\pm 0.032}$ \\
4 & Multiple Antibiotics & Current vs.\ Start-1 & $t_{\text{SI}}$ & 391 & 0.18 & $0.65 \mathit{\pm 0.052}$ & $0.71 \mathit{\pm 0.050}$ \\
5 & Antibiotics and Blood Culture & Current vs.\ Start-1 & $\min(t_{\text{sofa}}, t_{\text{SI}})$ & 464 & 0.19 & $0.67 \mathit{\pm 0.030}$ & $0.72 \mathit{\pm 0.041}$ \\
6 & Antibiotics and Body Fluids & Current vs.\ Minimum (24h) & $t_{\text{sofa}}$ & 662 & 0.20 & $0.72 \mathit{\pm 0.029}$ & $0.80 \mathit{\pm 0.024}$ \\
7 & Antibiotics and Body Fluids & Maximum vs.\ Minimum & $\max(t_{\text{SOFA}}, t_{\text{SI}})$ & 572 & 0.26 & $0.76 \mathit{\pm 0.029}$ & $0.84 \mathit{\pm 0.022}$ \\
8 & Antibiotics and Blood Culture & Current vs.\ Minimum (6h) & $\max(t_{\text{SOFA}}, t_{\text{SI}})$ & 717 & 0.27 & $0.71 \mathit{\pm 0.032}$ & $0.77 \mathit{\pm 0.030}$ \\
9 & Antibiotics $\geq 2$ Doses and Body Fluids & Current vs.\ Minimum (24h) & $\max(t_{\text{SOFA}}, t_{\text{SI}})$ & 755 & 0.28 & $0.71 \mathit{\pm 0.027}$ & $0.81 \mathit{\pm 0.023}$ \\
\bottomrule
\end{tabular}
}
\caption{Training results for sepsis forecasting on the SepsisExp dataset using ground-truth labels and various Sepsis-3 implementations. Evaluation was conducted on ground-truth data. Non-varied components were set to SOFA-1 (SOFA-Version), LOCF (Data-Imputation), and [48, 24] (SI-Window). Mean and standard deviation of Prediction F1 and Prediction AUROC are based on 10 training runs per implementation variant, evaluated on 10 differently balanced test sets.}
\label{tab:training_results_sampled}
\end{table}

\subsection*{Results}
As expected, models trained on Sepsis-3 labels perform worse than those trained on expert labels (Table~\ref{tab:training_results_sampled}). The ground-truth model achieves a mean Prediction F1 score of 78\% (minimum 75\%, maximum 83\%) and a mean Prediction AUROC of 87\% (minimum 85\%, maximum 90\%), whereas models trained on Sepsis-3 labels achieve 65--76\% mean Prediction F1 and 69--84\% mean Prediction AUROC. In general, implementations with greater agreement to the ground truth (higher Implementation F1) also yield better prediction performance. For example, variants~1 and~3 have low Implementation F1 scores (6\% and 13\%) and achieve only 69\% and 70\% mean Prediction AUROC, whereas variants~8 and~9 attain higher Implementation F1 scores (27\% and 28\%) and mean Prediction AUROC scores of 77\% and 81\%. Similarly, Prediction F1 scores for variants~1 and~3 are 65\% and 66\%, whereas variants~8 and 9 achieve 71\% Prediction F1.

Variance across test sets also increases when fewer positive sepsis cases are available for training. For instance, variants~3 and~4, which have the fewest positive cases, show standard deviations of 6\% and 5.2\% in mean Prediction F1, compared to 2\% and 3.2\% for variants~2 and~9, which have the most.

The best-performing variants in terms of mean Prediction F1 are~2, 6 and~7, with variant~7 coming within 2\% of the ground-truth model's mean Prediction F1. Using Prediction F1 and AUROC as comparison metrics, the approximate randomization test found a significant difference (p $\leq$ 0.05) between the ground-truth model's predictions and those of every variant on all test sets. Variant~7 is the only exception, showing no significant difference (p > 0.05) on six test sets for Prediction F1 and on four test sets for Prediciton AUROC.

\subsection*{Discussion} 

Experiment~3 confirms that models trained on Sepsis-3 labels perform significantly worse than models trained on expert labels, using the approximate randomization test. The exception is variant~7, whose performance comes moderately close to that of the expert-label models, to the point that the test does not always detect a significant difference, depending on the test set.

Prediction performance generally improves as Sepsis-3 implementations better match the ground truth: Prediction AUROC and F1 for models trained on Sepsis-3 implementations are 18 AUROC points and 13 F1 points lower than for expert-label models in the case of the worst Implementation~F1. This gap narrows to 3 Prediction AUROC points and 2 Prediction F1 points for the best Implementation~F1.

Variants~2, 6, and~7 perform considerably better than would be expected based on their Implementation F1 scores. This can be explained partially by the fact that all three use body fluid cultures in the SI definition \textit{Antibiotics and Body Fluids}. This feature appears to be a strong predictor of the ground truth label in the SepsisExp dataset, which likely explains the unexpectedly good performance of these variants. 

Another factor contributing to the strong performance of some predictors is the definition of sepsis onset as $\max(t_{\text{SOFA}}, t_{\text{SI}})$, which variant~7 shares with variants~8 and~9. This definition assigns sepsis onset to the later of the two events, potentially inflating performance in early prediction tasks: rather than anticipating sepsis, models may learn to infer organ dysfunction or suspected infection from evidence of the other. Consistent with Experiment~2, these results indicate that no single implementation is universally optimal for both diagnostic and prognostic prediction tasks.

\section*{Conclusion}
In this study, we treated the Sepsis-3 definition as a measuring model and quantified the variability introduced by different implementations of its derived functions and axioms. We further measured the deviation of Sepsis-3 labels from expert-generated ground truth labels and evaluated how this mismatch affects machine learning models for early sepsis prediction.

Experiment~1 compared multiple Sepsis-3 implementation variants and identified the SI-Definition, Sepsis-Onset, and OD-Function as the primary sources of variability. From a measurement-theoretic perspective, Sepsis-3 must be seen an inconsistent measuring model whose implementation choices introduce substantial measurement variability. Consequently, AI studies are often not directly comparable, even when they claim to implement the same consensus definition and rely on identical underlying EHR data.

Experiment~2 compared Sepsis-3 implementation variants against site-specific ground truth labels and reached the same conclusion. It further showed that the implementations mainly differ in their sensitivity and specificity, yet none closely matches expert annotations. Consequently, Experiment~3 demonstrated that prediction models trained on Sepsis-3 labels inherit this mismatch and consistently underperform models trained on expert labels.  We showed that the gap in prediction performance can be narrowed considerably by aligning Sepsis-3 implementations to expert labels according to their similarity. However, in our experiments, the Sepsis-3 implementations that best align to our expert labels are the ones that determine sepsis
onset at the latest possible time, and are thus less suitable for early prediction. 
Together, Experiments~2 and~3 show that the preferred implementation depends on the site-specific ground truth that defines the prediction target and on the intended prediction task, such as sepsis prognosis, mortality prediction, or patient phenotyping. Careful alignment of the Sepsis-3 definition with site-specific expert labels, and a thoughtful consideration of the prediction task, is thus essential for optimal early prediction on real-world clinical data. Alternatively, researchers could adopt one of the publicly available, established implementations of Sepsis-3\cite{MIMIC-Code, ReynaETAL:19, BennettETAL:23}. Results from Experiments 2 for these implementations can be found in the Supplementary Information. 

Looking ahead, if Sepsis-3 labels are to be used for real-world AI prediction, future work should investigate how expert annotations and Sepsis-3 labels can be combined to train robust sepsis prediction models. Although the machine learning literature offers robust methods for addressing challenges such as covariate shift~\cite{TranchelliniETAL:26}, label shift~\cite{LiptonETAL:18,AzizzadenesheliETAL:18}, and label noise~\cite{LiETALactll:25} in medical AI, these techniques address only part of the problem. We instead advocate a complementary, rule-based approach to resolving disagreements between Sepsis-3 measurements and expert diagnoses. The BLUP analysis in Table~\ref{tab:blup_means} provides an interpretable decomposition of the contribution of individual Sepsis-3 components—such as SI-Definition, Sepsis-Onset, and OD-Function—to the observed discrepancies with expert labels, and can be used to align Sepsis-3 definitions with expert labels. We argue that these discrepancies should not be treated primarily through statistical correction techniques such as domain adaptation, importance sampling, or calibration. Rather, systematic mismatches between Sepsis-3 measurements and expert diagnoses should first be identified and made explicit in an interpretable manner. Only then can the Sepsis-3 implementation be adapted to site-specific patient populations through clinically motivated refinements of the underlying measurement model. This perspective opens a new research direction toward learning principled exceptions to medical guidelines, analogous to expert-derived extensions of the SOFA and Sepsis-3 frameworks developed for specific therapies and patient subgroups with particular comorbidities~\cite{CentnerETAL:20,LeeETAL:22,AlrawashdehETAL:24,RanzaniETAL:25}.

In sum, our work addresses a fundamental methodological challenge that has implications that extend well beyond sepsis prediction to the broader development and evaluation of AI methods using consensus-derived clinical labels. Since there is no universally optimal Sepsis-3 implementation, transparency in reporting of implementations of consensus definitions and their alignments with site-specific expert labels, together with open sharing of
code and data, is essential for reproducibility and comparability and has long been recognized as a prerequisite for trustworthy AI in medicine~\cite{Ioannidis:05,GoodmanETAL:16,HaibeKainsETAL:20}. 
 
\section*{Methods}
\subsection*{Datasets}
For our experiments, we used an updated version of the SepsisExp dataset~\cite{SchamoniETAL:22,LindnerETAL:22}, comprising 2,511 ICU patients treated at the University Medical Centre Mannheim (Germany) between 2016 and 2022. The dataset includes expert annotations collected through daily questionnaires in which ICU physicians recorded whether a patient had developed sepsis during the preceding 24 hours. For a subset of 126 patients, inter-rater reliability was assessed using Krippendorff's $\alpha$, yielding 0.94 and indicating excellent agreement. Use of the dataset was approved by Medical Ethics Commission II of the Medical Faculty Mannheim, Heidelberg University, Germany (2023-894). Throughout this paper, these expert annotation times are denoted by $t_{\text{Gold}}$.

We additionally used the MIMIC-3 v1.4 dataset~\cite{JohnsonETAL:16}, containing records of 38,597 ICU patients treated at Beth Israel Deaconess Medical Center between 2001 and 2012, and the eICU dataset~\cite{PollardETAL:18}, comprising 139,367 ICU admissions from 335 US hospitals between 2014 and 2015. Following previous work~\cite{WangETAL:22,TangETAL:24}, sepsis labels for eICU were generated from time-stamped ICD diagnoses. Besides ICD codes explicitly indicating sepsis, we also considered code combinations satisfying the Angus criteria~\cite{AngusETAL:01}. Details are provided in the Supplementary Information. In contrast, MIMIC-3 does not associate ICD codes with diagnosis times, preventing the generation of comparable sepsis labels.

For all datasets, variables required to compute SOFA scores were aggregated to hourly resolution. When multiple measurements were available within an hour, the value corresponding to the highest SOFA score was retained. Additional preprocessing, particularly of antibiotic administration records in MIMIC-3 and eICU, was adapted from the \textit{ricu} framework~\cite{BennettETAL:23}. Because eICU does not contain body fluid culture data required for the original Sepsis-3 suspected infection definition~\cite{MoorETALPredicting:23}, only the Multiple Antibiotics variant (Table~\ref{tab:sepsis_vars}) could be used to identify suspected infections. Finally, we excluded patients younger than 18 years, ICU stays shorter than 48 hours, and patients diagnosed with sepsis within the first 48 hours after admission. After these exclusions, the final cohorts comprised 1,961 patients from SepsisExp, 25,421 from MIMIC-3, and 69,987 from eICU.

\subsection*{Evaluation Metrics}
Sensitivity, specificity, Matthews correlation coefficient (MCC), and the F1 score were used to compare Sepsis-3 implementation variants. Although the Sepsis-3 definition can, in principle, assign multiple Sepsis-Onset times ($t_\text{SEPSIS}$) to a patient, we considered only the earliest onset and compared it with the expert annotation time $t_{\text{Gold}}$.

\begin{figure}[!htb]
    \centering
    \includegraphics[width=0.6\textwidth]{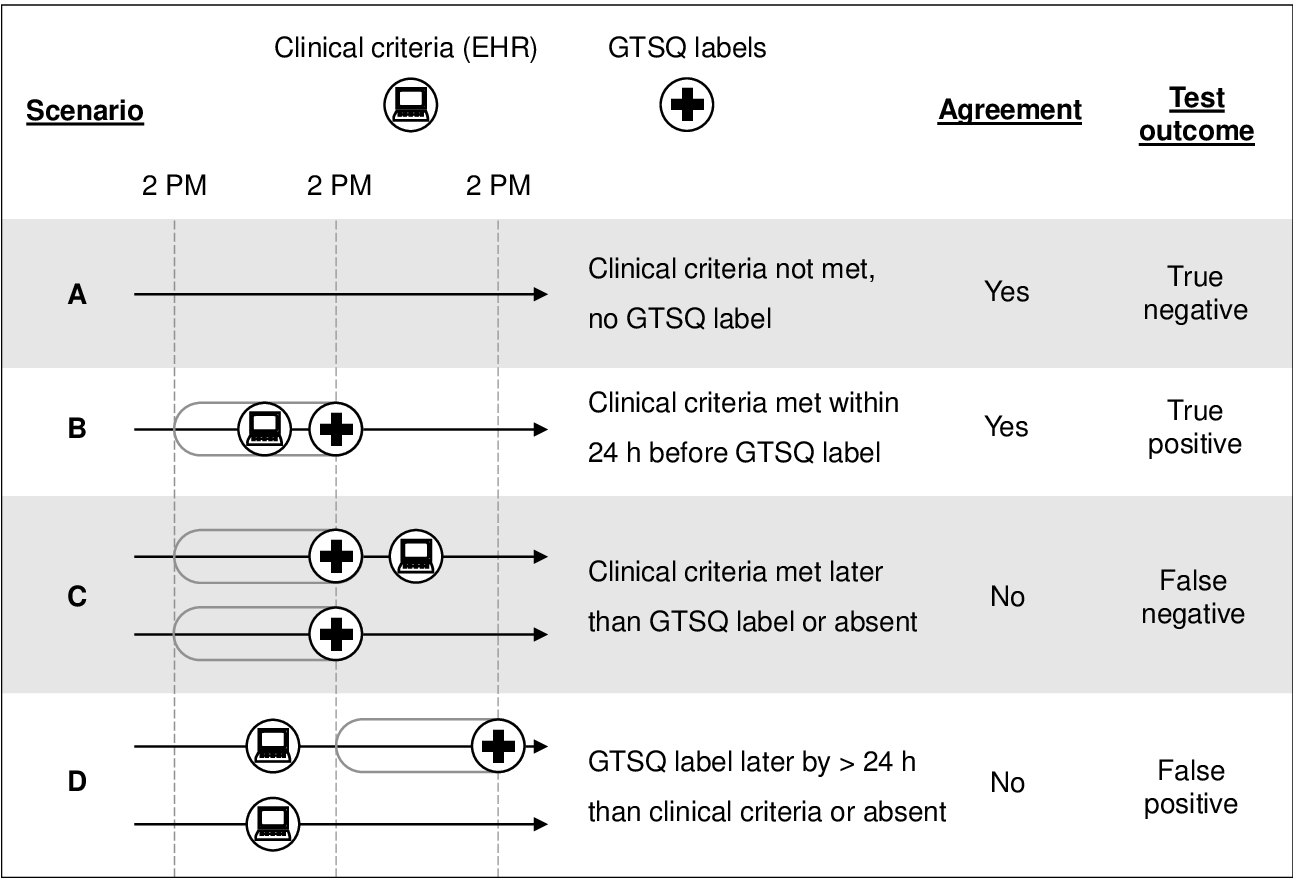}
    \caption{An overview of the different situations covered in the Lindner Criterion for comparing Sepsis-3 labelings with ground truth labels. The GTSQ (Ground Truth for Sepsis Questionnaire) refers to the questionnaire used to record the Sepsis Ground Truth Labels in SepsisExp. Graphics from Lindner et al. \cite{LindnerETAL:22}}
    \label{fig:lindner_criterion}
\end{figure}

To construct contingency tables from the sets of $t_\text{SEPSIS}$ and $t_{\text{Gold}}$, we adopted the evaluation procedure proposed by Lindner et al.~\cite{LindnerETAL:22}. A prediction was counted as a true positive if $t_\text{SEPSIS}$ occurred within 24 hours before $t_{\text{Gold}}$. A true negative corresponded to patients without either a $t_\text{SEPSIS}$ or a $t_{\text{Gold}}$. False positives occurred when $t_\text{SEPSIS}$ preceded $t_{\text{Gold}}$ by more than 24 hours or when no $t_{\text{Gold}}$ existed. False negatives comprised cases in which $t_\text{SEPSIS}$ occurred only after $t_{\text{Gold}}$ or where an expert annotation existed but no Sepsis-3 onset was assigned (Figure~\ref{fig:lindner_criterion}).

For Experiment~1, which compares Sepsis-3 implementations with one another rather than with expert labels, we modified the Lindner criterion to ensure symmetry. Specifically, a true positive was defined as a $t_{\text{SEPSIS}}$ occurring within $\pm12$ hours of the reference time instead of within the preceding 24 hours. This prevents the number of true positives from depending on which implementation serves as the reference. Because restricting the comparison to the earliest onset time discards information when both implementations assign multiple sepsis onsets, we additionally compared the complete hourly sepsis labeling vectors. These binary vectors were first smoothed with a Gaussian filter, after which their cosine similarity was computed.

\subsection*{Linear Mixed Effects Models}
Linear mixed-effects models (LMEMs)~\cite{PinheiroBates:00,Demidenko:13,RiezlerHagmann:24} were used to quantify the variability introduced by different Sepsis-3 implementation variants. For a stacked response vector $\mathbf{Y}$ with $N$ observations, an LMEM is given by

\begin{equation}
\mathbf{Y} = \mathbf{X}\boldsymbol{\beta} + \mathbf{Z}\mathbf{b} + \boldsymbol{\varepsilon},
\end{equation}

where $\mathbf{X}$ and $\mathbf{Z}$ are the design matrices for the fixed effects $\boldsymbol{\beta}$ and random effects $\mathbf{b}$, respectively, and $\boldsymbol{\varepsilon}$ denotes the residual error.

In our analysis, the implementation variants were modeled as independent random effects. To estimate variance components, we fitted random-effects-only models in which the response variable was one of the evaluation metrics (e.g., sensitivity, specificity, MCC, or F1), while the intercept $\beta_0$ served as the sole fixed effect, representing the mean metric value across all implementation variants. The estimated random-effect variances quantify the contribution of each implementation component to the overall variability. In addition, we computed the best linear unbiased predictors (BLUPs) for each implementation variant. The BLUPs quantify the deviation of individual variants from the overall mean, allowing us to identify implementations that improve or degrade the performance of the Sepsis-3 definition with respect to a given evaluation metric.

\subsection*{Sepsis Prediction}
The training labels for sepsis prediction were derived from nine representative Sepsis-3 implementation variants and the expert ground-truth labels. The representative variants were selected by first estimating the F1 score for all combinations of the three dominant implementation components—SI-Definition, Sepsis-Onset, and OD-Function—using the corresponding BLUPs. The resulting combinations were then partitioned into clusters via K-means. Although the elbow method indicated that four clusters were optimal, nine clusters were chosen to include sufficient variations at all component levels while a substantially higher number of clusters would have made model training computationally prohibitive. For each cluster, the implementation closest to the centroid was selected as the representative variant. The remaining implementation components were fixed across all variants to the settings with the highest estimated F1 score: LOCF for Data-Imputation, a SI-Window of $[-48,+24]$ hours, and SOFA-1 for the SOFA-Version. A separate prediction model was trained for each representative implementation and for the expert ground-truth labels.

Sepsis prediction was formulated as a binary classification task with a six-hour prediction horizon. Given all clinical observations up to hour $t$ of a patient's ICU stay, the model predicts whether sepsis onset occurs at time $t+6$. Training samples were then generated using a growing-window strategy with a stride of six hours, where each successive sample contained all available observations from the beginning of the usable stay up to the current prediction time, with a minimum window size of 24 hours. For patients who developed sepsis, only observations preceding the first onset were retained to avoid post-onset information leakage. Finally, all variable-length sequences were padded with zeros to a maximum length of 1,024 time steps (or truncated by retaining the most recent observations if longer), while the original sequence lengths were preserved for model processing. The input consisted of 53 hourly clinical variables, imputed using LOCF and standardized with the mean and standard deviation of the training set. Patients were stratified by the expert sepsis labels and split into training, development, and test sets comprising 1,371, 197, and 393 patients, respectively. The development and test sets were balanced by random undersampling.

The prediction model is based on a transformer architecture~\cite{VaswaniETAL:17} that has been tailored to clinical time series forecasting and 24 hours sepsis prediction~\cite{StaniekETAL:24mlhc}. 
At each time step, the clinical variables are projected into the model embedding space and augmented with sinusoidal positional encodings. The resulting sequence is processed by two transformer encoder layers with a model dimension of 512, eight attention heads, and a feed-forward dimension of 2,048. A classification head uses a single learned query vector to attend to the encoder outputs and generate a fixed-length representation of the entire time series, which is passed through a feed-forward network to produce the prediction logit.

All models were trained using the AdamW optimizer with an initial learning rate of $3\times10^{-5}$ and a batch size of 64 for up to 100 epochs. The learning rate was scheduled using linear warmup for the first 400 optimization steps, followed by cosine annealing over 70,000 steps, after which it remained at zero for the rest of training. Optimization employed BCEWithLogitsLoss, where the positive class weight was computed as half the ratio of negative to positive samples in the training set to compensate for class imbalance. These hyperparameters were selected by tuning on the development set. The network architecture and all hyperparameters were kept identical across implementation variants and the expert labels, ensuring that differences in prediction performance are attributable solely to differences in the training labels. The F1 score is reported at the decision threshold optimized on the development set, whereas the AUROC is threshold independent.

\section*{Data availability}
The data used in this paper were extracted from the MIMIC-3 and eICU datasets; the SepsisExp dataset was also used. MIMIC-3 and eICU are publicly available at \url{https://physionet.org/content/mimiciii/1.4/} and \url{https://eicu.mit.edu/} respectively. The SepsisExp dataset is available at \url{https://www.cl.uni-heidelberg.de/statnlpgroup/sepsisexp/}.

\section*{Code availability}
The code for preprocessing the three datasets (MIMIC-3, eICU, and SepsisExp) and the code necessary to reproduce the experiments described in this paper are available on \url{https://github.com/StatNLP/sepsis3-inconsistent-measuring-model}. This repository also contains a description of the exact preprocessing steps and a guide for reproducing the experimental results.

\section*{Acknowledgements}
We would like to thank Simone Britsch, Georgia Koppe, Holger A. Lindner, and Richard Zowalla for valuable comments on early versions of the paper. 
The research reported in this paper was partially supported by the German Research Foundation (DFG Grant RI 2221/9-1) and a Transfer Grant from the Interdisciplinary Center for Scientic Computing, Heidelberg (IWR).

\section*{Author contributions statement}
All authors contributed to the conceptual framework and revision of the first draft of the paper. J.M. conducted the literature review on different types of sepsis, conducted experiments 1, 2 and 3, and wrote parts of the manuscript. M.S. prepared the data for MIMIC-3 and eICU. Y.H. conducted Experiment 3. V.S. acquired and processed the SepsisExp data and was the main point of contact for medical queries. S.R. conceived and supervised the project and wrote parts of the manuscript.

\newpage
\title{\LARGE Supplementary Information}

\maketitle

% ===================== SECTION 1 =====================
\section{eICU}

\subsection{ICD-Based Sepsis Labels}
The sepsis labels for the eICU dataset were generated using the dataset's diagnosis table, which contains diagnoses and timestamps entered by medical staff for each patient, with diagnoses specified via ICD-9 codes. Labels were derived from these codes as follows: for patients with an ICD code explicitly indicating sepsis (785.52, 995.91, or 995.92), the timestamp of that diagnosis was used directly as the sepsis label. For patients without a sepsis-specific ICD code, the Angus criterion \cite{AngusETAL:01} was applied instead. This criterion classifies a patient as septic if they have ICD codes indicating both an infection and organ failure \cite{AngusETAL:01}. For the eICU dataset, temporal proximity between the two codes was additionally required: the organ failure code had to be assigned within 48 hours before or 24 hours after the infection-related code. Where this criterion was met, the earlier of the two timestamps was taken as the sepsis onset.

\subsection{Sepsis-3 Compared to ICD-Based Annotations}
A comparison of the ICD-based sepsis labels generated for the eICU dataset with the annotations produced by the implementation variants of the Sepsis-3 definition confirms many of the findings from Experiment 2, while also revealing accuracy problems with labels generated from ICD codes.
An analysis of variance (LMEM) applied to the eICU data showed that the two components accounting for the most variance in the metrics were the OD function and sepsis onset. These were also two of the three highest-variance components in Experiment 2. The third component, the SI definition, is absent from the eICU analysis, since only the "Multiple Antibiotics" variant of the SI definitions can be applied to eICU. As in Experiment 2, the SOFA version, data imputation method, and SI window contributed little to no variance, depending on the metric considered. A notable difference from Experiment 2, however, is that sepsis onset accounts for a substantially larger share of the variance in the specificity metric for the eICU data (see Table \ref{tab:Def_gold_scores_eicu}).

\begin{table}[htbp]
\centering
\resizebox{\textwidth}{!}{%
\begin{tabular}{l rrrr}
\toprule
Variance Component & Sensitivity $ \sigma^2$ (\%) & Specificity $ \sigma^2$ (\%) & MCC $ \sigma^2$ (\%) & F1 $ \sigma^2$ (\%) \\
\midrule
Sepsis-Onset    & \textbf{21.5012} & 30.4298 & \textbf{37.2031} & \textbf{34.0450} \\
OD-Function     & 10.6839 & \textbf{33.4513} & 21.6736 & 17.4022 \\
SOFA-Version       &  1.1988 &  3.8639 &  6.5947 &  5.2812 \\
Data-Imputation &  1.8866 &  7.6105 &  5.7636 &  3.6713 \\
SI-Window       &  1.1039 &  2.3684 &  2.8341 &  2.7392 \\
\midrule
Residual        & 63.6257 & 22.2761 & 25.9308 & 36.8611 \\
\bottomrule
\end{tabular}
}
\caption{Variance in sensitivity, specificity, MCC, and F1 across different Sepsis-3 implementation variants was analyzed using the eICU dataset and assessed with a linear mixed-effects model.}
\label{tab:Def_gold_scores_eicu}
\end{table}

\section{Interaction Effects of the Sepsis-3 Components}
In addition to the LMEM used in Experiment 2, which modeled the individual components of the Sepsis-3 definition as independent effects, we fitted a second LMEM that additionally accounts for pairwise interaction effects between components. The results are shown in Table~\ref{tab:Def_gold_scores_umm_interaction}. As in the independent-effects model, SI-Definition, Sepsis-Onset, and OD-Function remain the largest variance components across all metrics. However, the independent effect of OD-Function is markedly smaller for Sensitivity, MCC, and F1 than in the Experiment 2 model, since for these three metrics the interaction effect between Sepsis-Onset and OD-Function is substantial. All other interaction effects are negligible across metrics, and the independent effects of SOFA-Version, Data-Imputation, and SI-Window remain small, consistent with Experiment 2.

Overall, this analysis confirms the findings of Experiment 2: SI-Definition, Sepsis-Onset, and SI-Window contribute the most variance, while the remaining components contribute little to annotation variability. Additionally, the interaction between Sepsis-Onset and OD-Function substantially reduces the independent effect of OD-Function. This can be explained as follows: except for the \textit{Baseline} variant, all OD-Function variants detect a SOFA score increase of $\geq2$ within the SI-Window; they differ not in whether this change is detected, but in \textit{when} it is detected, which time point is defined as $t_{\text{SOFA}}$. Crucially, this shift in $t_{\text{SOFA}}$ only affects the outcome if the chosen Sepsis-Onset variant also uses $t_{\text{SOFA}}$ to determine $t_{\text{SEPSIS}}$. This dependency produces the strong interaction effect, which accounts for much of the independent OD-Function effect observed in Experiment 2.

\begin{table}[htbp]
\centering
\resizebox{\textwidth}{!}{%
\begin{tabular}{l rrrr}
\toprule
Variance Component & Sensitivity $\sigma^2$ (\%) & Specificity $\sigma^2$ (\%) & MCC $\sigma^2$ (\%) & F1 $\sigma^2$ (\%) \\
\midrule
\multicolumn{5}{l}{\textit{Independent Effects}} \\
\midrule
SI-Definition   & \textbf{57.2999} & \textbf{61.2768} &  1.2366 & \textbf{35.9644} \\
Sepsis-Onset    & 12.0679 &  0.4513 & \textbf{33.0522} & 24.2109 \\
OD-Function     &  4.5761 & 29.6737 & 14.1985 &  2.8176 \\
SOFA-Version    &  0.0000 &  0.0000 &  0.2047 &  0.0000 \\
Data-Imputation &  0.0000 &  0.1279 &  0.0000 &  0.0000 \\
SI-Window       &  0.4152 &  3.4646 &  0.9605 &  0.0000 \\
\midrule
\multicolumn{5}{l}{\textit{Interaction Effects}} \\
\midrule
Sepsis-Onset $\times$ OD-Function     & \textbf{14.4559} &  0.2239 & \textbf{33.6188} & \textbf{22.0505} \\
SI-Definition $\times$ OD-Function    &  1.3834 & \textbf{1.3378} &  0.8132 &  4.9157 \\
Sepsis-Onset $\times$ SI-Window       &  2.4499 &  0.3939 &  3.4889 &  2.5479 \\
OD-Function $\times$ SI-Window        &  2.3718 &  1.2361 &  1.4197 &  1.9262 \\
SI-Definition $\times$ Sepsis-Onset   &  1.3547 &  0.4046 &  3.1781 &  0.9779 \\
OD-Function $\times$ Data-Imputation  &  0.2222 &  0.1660 &  1.1369 &  0.5063 \\
Sepsis-Onset $\times$ SOFA-Version    &  0.1273 &  0.0035 &  0.6620 &  0.3950 \\
OD-Function $\times$ SOFA-Version     &  0.1242 &  0.0745 &  0.2394 &  0.2673 \\
SOFA-Version $\times$ Data-Imputation &  0.4495 &  0.4778 &  0.0111 &  0.2403 \\
SI-Definition $\times$ Data-Imputation&  0.0519 &  0.0252 &  0.3617 &  0.1963 \\
SI-Definition $\times$ SOFA-Version   &  0.0964 &  0.0098 &  0.2840 &  0.1925 \\
Sepsis-Onset $\times$ Data-Imputation &  0.0311 &  0.0002 &  0.1686 &  0.1189 \\
SI-Definition $\times$ SI-Window      &  0.2668 &  0.1188 &  0.3671 &  0.0807 \\
SI-Window $\times$ SOFA-Version       &  0.0021 &  0.0675 &  0.2483 &  0.0476 \\
SI-Window $\times$ Data-Imputation    &  0.0023 &  0.0174 &  0.0558 &  0.0116 \\
\midrule
Residual        &  2.2516 &  0.4486 &  4.2940 &  2.5322 \\
\bottomrule
\end{tabular}
}
\caption{Variance in matching SepsisExp ground truth labels in \%  including the effects of pairwise interactions.}
\label{tab:Def_gold_scores_umm_interaction}
\end{table}

% ===================== SECTION 2 =====================
\section{Results for Experiments 2 for public-domain Sepsis-3 implementations.}
This section summarizes the results of Experiments 2 and 3 for the well-known public-domain Sepsis-3 implementations (MIMIC-Code \cite{MIMIC-Code}, PhysioNet \cite{ReynaETAL:19}, and ricu \cite{BennettETAL:23}). Additionally, the best- and worst-performing implementation variants from Experiment 2 are presented to contextualize the results of the public-domain implementations.
The results of the various implementations for Experiment 2 are shown in Table \ref{tab:config_results}. While ricu is the best-performing of the three public implementations in terms of F1, it is outperformed by the best possible implementation variant by 6\%. Beyond F1, ricu is also outperformed by this variant on all other metrics except specificity. MIMIC-Code, by contrast, performs close to the worst implementation variant in terms of F1, achieving an F1 score of approximately 9\%, compared to 6\% for the worst variant. PhysioNet's performance falls between the other two implementations and closely matches the intercept of our LMEM across all metrics. Notably, PhysioNet achieves the highest specificity among the five definitions.

\begin{table}[htbp]
\centering
\resizebox{\textwidth}{!}{%
\begin{tabular}{>{\bfseries}l l l l l l rrrr}
\toprule
\multirow{2}{*}{\textbf{Definition}} & \multicolumn{5}{c}{\textbf{Configuration}} & \multicolumn{4}{c}{\textbf{Metrics}} \\
\cmidrule(lr){2-6} \cmidrule(lr){7-10}
\normalfont & SOFA-Version & SI-Definition & SI-Window & OD-Function & $t_\text{SEPSIS}$ & Sensitivity & Specificity & MCC & F1 \\
\midrule
Worst Definition
    & SOFA-1
    & Multiple Antibiotics
    & {[}48, 24{]}
    & Baseline
    & $\min(t_{\text{SOFA}}, t_{\text{SI}})$
    & 0.05 & 0.80 & -0.17 & 0.06 \\
MIMIC-Code\cite{MIMIC-Code}
    & SOFA-1
    & Antibiotics and Body Fluids
    & {[}48, 24{]}
    & Baseline
    & $\min(t_{\text{SOFA}}, t_{\text{SI}})$
    & 0.14 & 0.66 & -0.16 & 0.09 \\
PhysioNet\cite{ReynaETAL:19}
    & SOFA-1
    & Antibiotics $\geq4$ Days and Blood Culture
    & {[}24, 12{]}
    & Current vs.\ Minimum (24h)
    & $\min(t_{\text{SOFA}}, t_{\text{SI}})$
    & 0.16 & 0.83 & -0.02 & 0.19 \\
ricu\cite{BennettETAL:23}
    & SOFA-1
    & Antibiotics and Body Fluids
    & {[}48, 24{]}
    & Current vs.\ Minimum (SI-Window)
    & $t_{\text{SOFA}}$
    & 0.25 & 0.72 & -0.03 & 0.22 \\
Best Definition
    & SOFA-1
    & Antibiotics $\geq2$ doses and Body Fluids
    & {[}48, 24{]}
    & Current vs.\ Minimum (24h)
    & $\max(t_{\text{SOFA}}, t_{\text{SI}})$
    & 0.37 & 0.68 & 0.04 & 0.28 \\
\bottomrule
\end{tabular}%
}
\caption{Overview of the most frequently used implementation configurations, plus the worst and best configurations according to F1 in our evaluation (SepsisExp dataset). In all implementations, LOCF was chosen as the Data-Imputation method.}
\label{tab:config_results}
\end{table}

\FloatBarrier

\end{document}